\pdfoutput=1
\documentclass[letterpaper]{article}

\usepackage{aaai2027}
\usepackage[hyphens]{url}
\usepackage{graphicx}
\usepackage{natbib}
\usepackage{caption}
\usepackage{amsmath}
\usepackage{amssymb}
\usepackage{booktabs}
\usepackage{multirow}

\title{When Should Gene Semantics Correct Graph-Based Perturbation Predictions?}

\author{
    Binrui Zhang\textsuperscript{\rm 1}\equalcontrib,
    Chunchen Wang\textsuperscript{\rm 1}\equalcontrib,
    Li Sun\textsuperscript{\rm 1}\thanks{Corresponding authors.},\\
    Guangyu Wang\textsuperscript{\rm 1},
    Philip S. Yu\textsuperscript{\rm 2},
    Chuan Shi\textsuperscript{\rm 1}\footnotemark[2]
}
\affiliations{
    \textsuperscript{\rm 1}Beijing University of Posts and Telecommunications, Beijing, China\\
    \textsuperscript{\rm 2}University of Illinois Chicago, Chicago, IL, USA\\
    \{zhangbinrui, wangchunchen, lsun, guangyu.wang, shichuan\}@bupt.edu.cn, psyu@uic.edu
}

\begin{document}

\maketitle

\begin{abstract}
Single-cell perturbation assays measure gene-expression responses to genetic interventions, but their condition space precludes exhaustive measurement. Prediction can therefore prioritize unmeasured conditions. Gene dependencies are naturally represented as graphs: coexpression and functional relations let graph models transfer observed effects, yet sparse training or graph support weakens extrapolation. Pretrained representations provide complementary knowledge, but may perturb reliable graph responses in the current context. Thus, for each unmeasured condition, the model must decide whether semantic information should correct the graph prediction and by how much without observing its response. We propose \textbf{G}raph-grounded \textbf{S}emantic \textbf{R}outing (GSR), a framework for single-cell perturbation prediction. GSR builds a topology-aware graph response, maps frozen text-derived semantics through a zero-initialized translator to a candidate perturbation-track residual, and uses a label-free Evidence Gate for bounded condition-wise admission. To our knowledge, GSR is the first perturbation-prediction framework to make graph--semantic reliability explicit, label-free, and auditable at the condition level. Across six benchmark datasets evaluated with Systema, GSR has the highest three-seed mean 20-DE correlation, with relative gains of up to 67.5\% over the strongest non-GSR baseline. Analyses show that reliability varies by condition and that unconditional semantic admission can degrade prediction.
\end{abstract}

\section{Introduction}
\label{sec:introduction}

Cells are the basic structural and functional units of life. Their responses to genetic or environmental interventions shape development, disease, drug action, and therapeutic discovery. Single-cell perturbation assays alter one or more genes and measure expression changes across thousands of genes, providing direct evidence for gene function, genetic interactions, and candidate therapies \cite{adamson2016,dixit2016,datlinger2017cropseq,replogle2022}. Yet the experimental space grows rapidly with targets, combinations, cell contexts, and time points; each condition requires culture, perturbation delivery, and sequencing. Exhaustive measurement is infeasible. We therefore formulate prediction as supervised multivariate regression from a control-cell state and intervention to a gene-expression response, allowing unmeasured conditions to be prioritized for validation \cite{norman2019manifolds,peidli2023scperturb}.

Genes act through coexpression programs, functional relations, and pathways, making graphs a natural representation of their dependence. GEARS propagates observed effects over coexpression and functional graphs, while TxPert integrates multiple knowledge graphs \cite{roohani2024gears,wenkel2026txpert}. Their reliability, however, depends on context-relevant support from training perturbations and graph neighborhoods. Meanwhile, pretrained representations learned from large expression collections or functional text provide complementary coverage \cite{cui2024scgpt,theodoris2023geneformer,hao2024scfoundation,chen2023genept,istrate2024scgenept}. These priors can help weakly supported targets, but are not learned for the current experiment and need not be reliable in every context.

\begin{figure}[t]
    \centering
    \includegraphics[width=0.95\columnwidth]{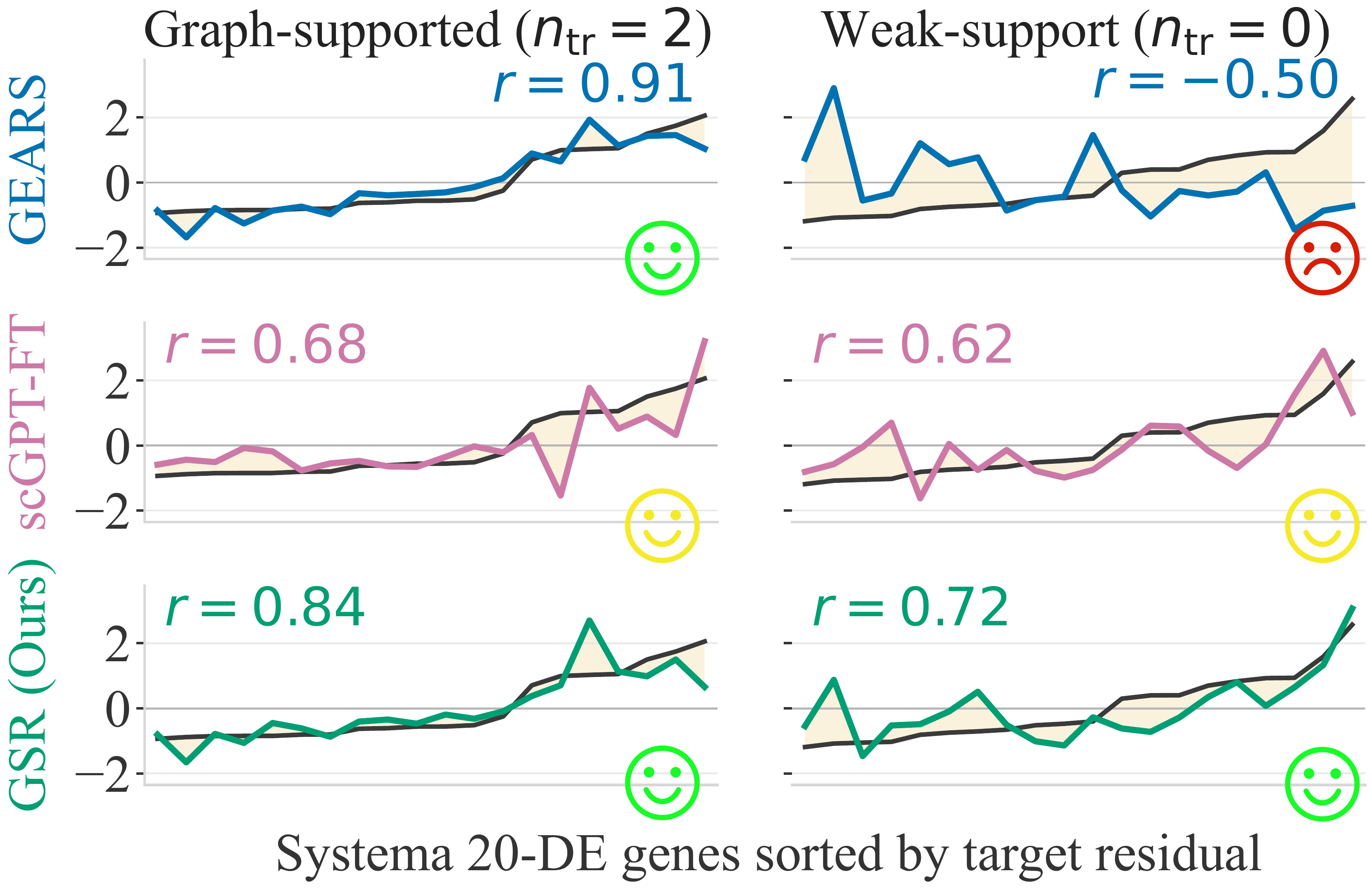}
    \caption{Representative held-out Norman2019 conditions. Gray curves are target residuals, colored curves predictions, and shaded bands show gaps over selected Systema 20-DE genes \cite{vinas2026systema}.}
    \label{fig:data_motivation}
\end{figure}

Figure~\ref{fig:data_motivation} makes this condition-dependent reliability concrete on Norman2019. When target genes have strong training support or obtain sufficient context-relevant information from related graph neighborhoods, graph-grounded prediction can recover the condition response. Conversely, when direct training support is weak, local graph relations may not retain enough condition-specific information to characterize the perturbation effect; representations learned from broader expression data or external knowledge can then provide a different cue for extrapolation. This example does not imply that either prior is uniformly superior. Rather, the two sources play different roles across support regimes. The key question is therefore not simply how to concatenate graph information and external representations, but, for each unmeasured condition, whether the graph-side prediction is already reliable, whether external knowledge should intervene, and how much correction should be admitted.

This question exposes two design challenges. First, a graph edge indicates a relation, not its importance to the current intervention. One-hop aggregation can blur distinct structural roles and miss relevant multi-hop paths, motivating topology-aware, intervention-relevant propagation. Second, external priors describe general gene function rather than the current cell response. Direct concatenation can introduce irrelevant information and alter a reliable graph prediction. Because an unseen condition has no true response, external knowledge should form a candidate correction whose admission is decided from label-free evidence.

To address these challenges, we propose \textbf{G}raph-grounded \textbf{S}emantic \textbf{R}outing (GSR), a framework for single-cell perturbation prediction. GSR constructs a graph response from coexpression and functional relations. TopoPE distinguishes similar neighborhoods with different structural roles, while perturbation-aware rewiring and multi-hop propagation recover intervention-relevant paths. A zero-initialized translator maps frozen text-derived semantics into a candidate perturbation-track residual while retaining the graph response as an anchor. Finally, the Evidence Gate uses label-free graph-side and semantic-side evidence to output a bounded admission weight. The prediction adds semantic correction only when supported, making the graph response, residual, and routing decision auditable without test responses or post-hoc selection.

Our contributions are as follows:
\begin{itemize}
    \item We formulate graph--semantic integration as a condition-wise reliability-control problem: the two sources are complementary, but neither is uniformly reliable, so semantic information should be admitted as a controlled residual rather than fused unconditionally.
    \item We propose \textbf{G}raph-grounded \textbf{S}emantic \textbf{R}outing (GSR), which retains a topology-aware graph-side response as an explicit anchor, translates frozen gene semantics into a perturbation-track residual, and uses label-free evidence for bounded condition-wise residual admission.
    \item Across six benchmark datasets evaluated with Systema, together with support-stratified analyses and targeted ablations, GSR improves perturbation-specific prediction while exposing its condition-wise routing decisions for audit.
\end{itemize}

\section{Related Work}
\label{sec:related_work}

\textbf{Graph-based perturbation prediction.}
Computational virtual-cell systems aim to predict cellular responses to
unmeasured interventions. Within this broader goal, graph predictors transfer
perturbation effects through biological neighborhoods. GEARS uses coexpression
and Gene Ontology graphs, while TxPert integrates multiple knowledge graphs
\cite{roohani2024gears,wenkel2026txpert}. GSR makes graph-support reliability
explicit: it preserves a structural response as an anchor and admits external
knowledge only as a residual.

\textbf{External knowledge for perturbation prediction.}
Expression-pretrained models and GenePT provide coverage beyond task-specific
graphs \cite{chen2023genept,cui2024scgpt,theodoris2023geneformer,hao2024scfoundation}.
PertAdapt fuses a frozen foundation representation with a GEARS-style encoder,
while PT-RAG learns cell-state-aware retrieval
\cite{bai2026pertadapt,difrancesco2026ptrag}. GSR instead translates
text-derived semantics into a perturbation-track correction and gates its
response-space residual rather than directly admitting it uniformly.

\textbf{Conditional routing and perturbation-centered evaluation.}
Mixture-of-experts and dynamic selection methods choose complete predictors
from learned or estimated competence
\cite{jacobs1991adaptive,shazeer2017moe,cruz2018dynamicselection}. GSR instead
retains the graph-side prediction and controls only a bounded semantic
displacement, without test performance as a routing feature. Systema and
scPerturBench show that perturbation-model rankings depend strongly on
evaluation design \cite{vinas2026systema,wei2026sperturbbench}.

\begin{figure*}[t]
    \centering
    \includegraphics[width=\textwidth]{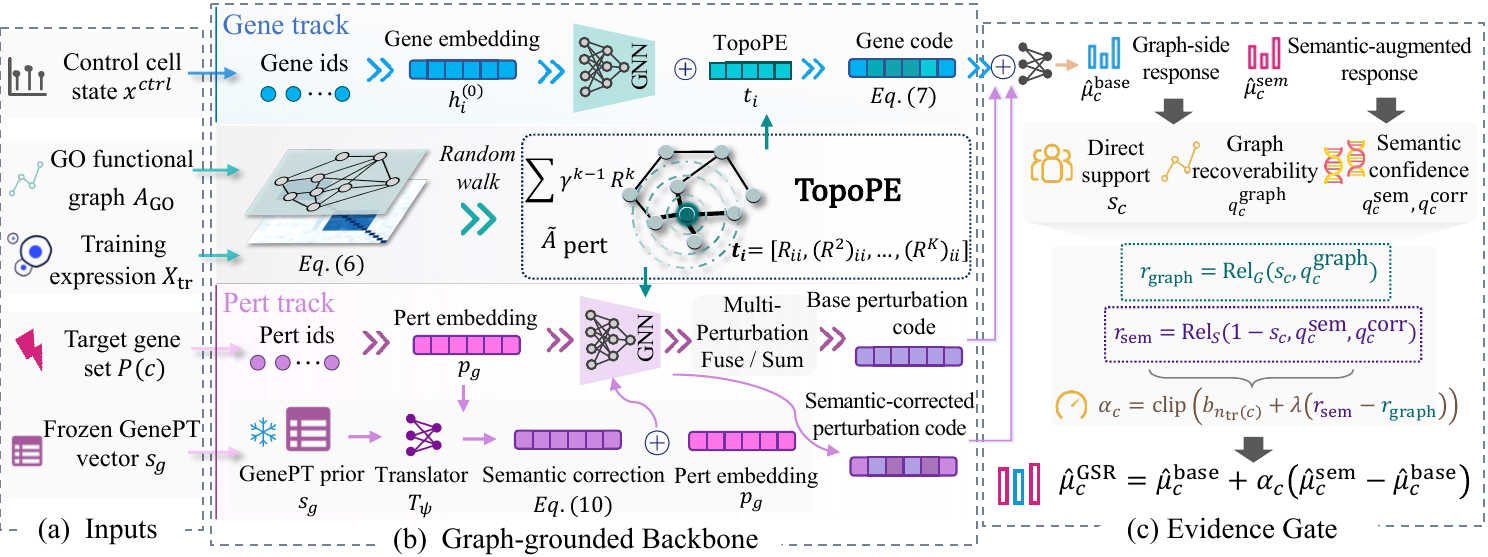}
    \caption{Overview of GSR. (a) GSR takes a control-cell state, the perturbation, training expression and functional structure, and frozen gene priors as inputs. (b) Its graph-grounded pathway constructs a response anchor, while a translator forms a candidate semantic residual in the perturbation track. (c) The label-free Evidence Gate determines the bounded residual-admission weight $\alpha_c$ for the final condition centroid.}
    \label{fig:method_overview}
\end{figure*}

\section{Problem Formulation}
\label{sec:problem}

\paragraph{Prediction and perturbation-specific evaluation.}
Let condition $c$ target genes $P(c)$, and let
$f_\theta(\mathbf{x}^{\mathrm{ctrl}},c)$ predict the response of a
control cell. Predictions are aggregated into a condition centroid
$\widehat{\boldsymbol\mu}_c$. Conditions, rather than cells, are split
into training, validation, and test sets. Following Systema \cite{vinas2026systema}, we evaluate
condition-specific effects after removing the shared perturbed-state
reference:
\begin{equation}
\bar{\boldsymbol\mu}^{\mathrm{tr}}_{\mathrm{pert}}
=
\frac{1}{|\mathcal C_{\mathrm{tr}}|}
\sum_{c\in\mathcal C_{\mathrm{tr}}}
\boldsymbol\mu_c .
\end{equation}
We then define the predicted and observed condition-specific effects as
\begin{equation}
\widehat{\boldsymbol\delta}_c = \widehat{\boldsymbol\mu}_c - \bar{\boldsymbol\mu}^{\mathrm{tr}}_{\mathrm{pert}}, \qquad \boldsymbol\delta_c = \boldsymbol\mu_c - \bar{\boldsymbol\mu}^{\mathrm{tr}}_{\mathrm{pert}}.
\end{equation}

\paragraph{Structured support.}
Let $\mathcal S^{\mathrm{tr}}_{\mathrm{single}}$ contain genes observed
as training single-gene perturbations. We define
\begin{equation}
n_{\mathrm{tr}}(c)
=
\sum_{g\in P(c)}
\mathbb I
\left[
g\in\mathcal S^{\mathrm{tr}}_{\mathrm{single}}
\right],
\qquad
s_c
=
\frac{n_{\mathrm{tr}}(c)}{|P(c)|}.
\end{equation}
The resulting label-free evidence vector is
\begin{equation}
\mathbf e_c
=
\left[
s_c,\,
q_c^{\mathrm{graph}},\,
q_c^{\mathrm{sem}},\,
q_c^{\mathrm{corr}}
\right].
\end{equation}
GSR maps this evidence to the bounded residual-admission weight
$\alpha_c$ defined in Eq.~\eqref{eq:final_alpha}.

\section{Methodology}
\label{sec:method}

As illustrated in Figure~\ref{fig:method_overview}, GSR performs residual routing in three stages. It first constructs a graph-side response from structure available in the training split. It then translates frozen gene semantics only into the perturbation track to produce a matched semantic-augmented response. Finally, the label-free Evidence Gate determines the bounded amount of the resulting semantic residual to admit for each condition.

\subsection{Model Inputs and Data Sources}

For condition $c$, the model receives a control-cell state $\mathbf{x}^{\mathrm{ctrl}}$ and target set $P(c)$. Shared inputs are training expression $X_{\mathrm{tr}}$, a GO-derived functional graph $A_{\mathrm{GO}}$ \cite{ashburner2000gene,geneontology2023}, and frozen GenePT vectors $\{\mathbf{s}_g\}$. The first two provide experiment-specific structure, whereas GenePT provides external gene-function knowledge. Validation and test expression do not enter graph construction or input formation. Both response paths use the same control state, target set, and structural inputs, making their decoded condition responses directly comparable.

\subsection{Graph-grounded Backbone}
\label{sec:backbone}

We construct $\widehat{\boldsymbol\mu}^{\mathrm{base}}_c$ from graph-grounded relations in the training split. Following the dual-track organization of GEARS \cite{roohani2024gears}, the gene track represents control-cell state and the perturbation track the intervention. Coexpression grounds the former in the measured context; a filtered functional graph supplies structural position and multi-hop paths for the latter.

\paragraph{Coexpression graph.}
Let $X_{\mathrm{tr}}\in\mathbb{R}^{N_{\mathrm{tr}}\times G}$ contain all training cells, including controls and perturbations. The backbone estimates
\begin{equation}
C_{ij}=\left|\mathrm{corr}
\left(X_{\mathrm{tr},:i},X_{\mathrm{tr},:j}\right)\right|,
\end{equation}
and retains strong local neighbors as the gene-track graph $A_{\mathrm{coexp}}$. This supplies cell-context-relevant relations without using validation or test cells.

\paragraph{Functional grounding and TopoPE.}
Let $A_{\mathrm{GO}}$ be a functional adjacency. GSR filters it through observed coexpression:
\begin{equation}
W=A_{\mathrm{GO}}\odot C,
\qquad
R=D^{-1}\mathcal{T}_{\tau}(W),
\label{eq:fused_graph}
\end{equation}
where $\mathcal{T}_{\tau}$ prunes weak edges and $D$ is the row-degree matrix. For gene $g_i$, the $K$-hop return signature and its injection are
\begin{equation}
\begin{gathered}
\mathbf{t}_i=\left[(R)_{ii},(R^2)_{ii},\ldots,(R^K)_{ii}\right],\\
\widetilde{\mathbf{h}}_i
=\mathbf{h}_i+\rho\,\phi_{\mathrm{topo}}(\mathbf{t}_i),
\end{gathered}
\label{eq:topope}
\end{equation}
where $\mathbf{h}_i$ is the gene-track GNN output, $\phi_{\mathrm{topo}}$ is an MLP, and $\rho$ scales structural injection. This return signature distinguishes genes with similar local neighbors yet different functional positions, augmenting local coexpression features before cross-track fusion and decoding.

\paragraph{Multi-hop perturbation graph.}
An analogous perturbation-space transition $R_{\mathrm{pert}}$ (retaining GO weights for unmeasured targets) defines the perturbation graph:
\begin{equation}
\widetilde{A}_{\mathrm{pert}}
=\mathcal{T}_{\epsilon}
\left(\sum_{k=1}^{K}\gamma^{k-1}R_{\mathrm{pert}}^k\right).
\label{eq:rewire}
\end{equation}
Here $\gamma\in[0,1]$ discounts distant paths (with $0^0{=}1$) and $\epsilon$ controls sparsity. The gene track propagates cellular state over $A_{\mathrm{coexp}}$, whereas the perturbation track propagates intervention identity over $\widetilde{A}_{\mathrm{pert}}$.
The diffusion sum exposes perturbation-relevant paths beyond one-hop GO neighbors \cite{klicpera2019appnp,gasteiger2019gdc,bruel2023rewiring}, while truncation and decay retain locality. Decoding and aggregation yield $\widehat{\boldsymbol\mu}^{\mathrm{base}}_c$, without assuming sufficient graph-side support for every held-out condition.

\subsection{Semantic Perturbation Augmentation}
\label{sec:semantic_augmentation}

We next construct a matched semantic-augmented response for comparison with the graph-side anchor. GenePT provides general gene-function knowledge, not the perturbation response of the current cell environment \cite{chen2023genept,istrate2024scgenept}. It is translated only into the perturbation track and does not modify the basal gene-state path.

Let $\mathbf{s}_g\in\mathbb{R}^{d_s}$ be the frozen GenePT representation of gene $g$, aligned to the canonical gene order after unambiguous alias normalization. Missing genes receive the mean matched-gene vector, with a coverage mask retained for auditing.

The semantic path learns a translator from the frozen semantic space to the perturbation hidden space:
\begin{equation}
\mathbf{b}_g=T_{\psi}(\mathbf{s}_g)
=W_2\,\sigma(W_1\mathbf{s}_g+\mathbf{a}_1)+\mathbf{a}_2.
\label{eq:translator}
\end{equation}
The final layer of $T_{\psi}$ is zero-initialized, so semantic augmentation begins from the state with no semantic correction and an uncalibrated prior does not perturb early optimization. For a targeted gene,
\begin{equation}
\widetilde{\mathbf{p}}_g
=\mathbf{p}_g+\mathbf{b}_g,
\label{eq:gsa_injection}
\end{equation}
enters perturbation-graph message passing; multi-gene conditions use permutation-invariant composition. Response reconstruction trains the translator. The semantic path does not take the graph-side centroid as input, but produces a second response under the same condition and structural construction; their decoded centroid difference defines $\Delta^{\mathrm{sem}}_c$.

\subsection{Evidence-Gated Semantic Residual Routing}
\label{sec:evidence_gate}

For an unseen condition, GSR must decide how much of the candidate residual $\Delta^{\mathrm{sem}}_c$ to admit. The lightweight Evidence Gate makes this decision using four label-free quantities available from the training data and the two prediction paths.

Direct support $s_c$ measures whether target genes were observed as training single-gene perturbations. Graph recoverability $q^{\mathrm{graph}}_c$ measures their connection to training-single anchors by combining coexpression support for the weakest target with graph-only perturbation similarity to nearby anchors. Semantic-neighborhood confidence $q^{\mathrm{sem}}_c$ is computed from non-self GenePT neighbors, and correction strength $q^{\mathrm{corr}}_c$ measures the size of the translated perturbation-track correction. For multi-gene conditions, the evidence emphasizes the weakest-supported target. 

Each continuous quantity is converted to a percentile rank among conditions in the same dataset and split seed. This puts evidence with different units and scales on a common range, allowing the fixed gate to compare their relative strength without treating graph degree, cosine similarity, or correction norm as calibrated probabilities.

These features yield graph-side and semantic-residual reliability scores:
\begin{align}
r^{\mathrm{graph}}_c
&=w_s s_c+w_g q^{\mathrm{graph}}_c,\\
r^{\mathrm{sem}}_c
&=v_c q^{\mathrm{corr}}_c+v_m q^{\mathrm{sem}}_c
+v_u(1-s_c),
\label{eq:reliability}
\end{align}
where nonnegative weights are fixed before test evaluation. The support-deficit term marks where semantic evidence may help; it does not assume that every unseen target is semantically recoverable.

Let $b_j$ be the semantic prior for conditions with $j=n_{\mathrm{tr}}(c)$ supported target genes. The unconstrained route is
\begin{equation}
\widetilde{\alpha}_c
=b_{n_{\mathrm{tr}}(c)}
+\lambda\left(r^{\mathrm{sem}}_c-r^{\mathrm{graph}}_c\right),
\label{eq:raw_alpha}
\end{equation}
where $\lambda$ controls sensitivity to the reliability margin. The bounded coefficient is
\begin{equation}
\alpha_c=\operatorname{clip}_{[\alpha_{\min},\alpha_{\max}]}
\left(\widetilde{\alpha}_c\right).
\label{eq:final_alpha}
\end{equation}
GSR starts from a support-dependent prior and raises admission when semantic evidence exceeds graph evidence. This cross-dataset policy uses decreasing priors and $(\alpha_{\min},\alpha_{\max})=(0.05,0.85)$, fixed before test evaluation.

\paragraph{Final residual routing.}
With the graph-side response, semantic-augmented response, and bounded admission coefficient defined, GSR outputs
\begin{equation}
\widehat{\boldsymbol\mu}^{\mathrm{GSR}}_c
=\widehat{\boldsymbol\mu}^{\mathrm{base}}_c
+\alpha_c\,\Delta^{\mathrm{sem}}_c,
\quad
\Delta^{\mathrm{sem}}_c
=\widehat{\boldsymbol\mu}^{\mathrm{sem}}_c
-\widehat{\boldsymbol\mu}^{\mathrm{base}}_c.
\label{eq:main_route}
\end{equation}
Here $\widehat{\boldsymbol\mu}^{\mathrm{base}}_c$ is the explicitly retained graph-side anchor, and $\widehat{\boldsymbol\mu}^{\mathrm{sem}}_c$ is the matched semantic-augmented response. Their difference $\Delta^{\mathrm{sem}}_c$ is the candidate semantic residual. The bounded weight $\alpha_c\in[0,1]$ scales only this residual; it neither selects complete predictors nor represents a mixture-of-experts probability.

The gate is a fixed post-training rule. For each held-out condition, the routing record contains the perturbation condition, raw and rank-normalized evidence, and resulting $\alpha_c$; it excludes observed test expression, Systema scores, and branch win--loss labels. Applied only after both paths are fixed, the gate has no routing loss and sends no gradients to reconstruction, keeping every decision inspectable.

\subsection{Training Objective}

The graph-side and semantic-augmented paths are trained separately with the same condition-balanced reconstruction-and-direction objective, following the condition-wise training design of GEARS \cite{roohani2024gears}. For $v\in\{\mathrm{base},\mathrm{sem}\}$,
\begin{equation}
\begin{aligned}
\mathcal{L}^{v}
&=\frac{1}{|\mathcal{C}_{\mathcal B}|}
\sum_{c\in\mathcal{C}_{\mathcal B}}
\left[\ell_{\mathrm{rec}}^{v}(c)
+\lambda_{\mathrm{dir}}\mathcal{L}^{v}_{\mathrm{dir},c}\right],\\
\ell_{\mathrm{rec}}^{v}(c)
&=\frac{\sum_{i\in\mathcal{B}_c}\sum_{g\in\mathcal M_c}
|\widehat{x}^{v}_{ig}-x_{ig}|^4}
{|\mathcal{B}_c||\mathcal M_c|},
\end{aligned}
\label{eq:training_objective}
\end{equation}
where $\mathcal M_c$ excludes genes identically zero under $c$. Here, $\ell_{\mathrm{rec}}^{v}(c)$ is the condition-wise fourth-power reconstruction error, and $\mathcal{L}_{\mathrm{dir},c}^{v}$ is the GEARS direction-consistency term relative to control.  Condition-balanced averaging gives each condition equal minibatch weight. The paths are trained independently with separate parameters, but use the same decoder architecture and output scale; their decoded centroids are therefore directly comparable in response space. The semantic path additionally optimizes $T_\psi$ while keeping GenePT frozen.

\begin{table*}[!t]
\centering
\small
\setlength{\tabcolsep}{0.5pt}
\newcommand{\dsrow}[2]{\multirow{2}{*}{\shortstack[l]{\textbf{#1}\\#2}}}
\newcommand{\methodsrc}[2]{\shortstack[c]{#1\\(#2)}}
\newcommand{\gsrhead}{\textbf{GSR (Ours)}}
\begin{tabular*}{\textwidth}{@{\extracolsep{\fill}}llcccccc@{}}
\toprule
\multirow{3}{*}[-0.7ex]{Dataset} & \multicolumn{1}{c}{\multirow{3}{*}[-0.7ex]{Metric ($r\uparrow$)}}
& \multicolumn{2}{c}{Statistical controls}
& \multicolumn{3}{c}{Learned baselines}
& \multicolumn{1}{c@{}}{Proposed} \\
\cmidrule(lr){3-4}\cmidrule(lr){5-7}\cmidrule(l){8-8}
 & &
\methodsrc{nonctl mean}{Systema~\citeyear{vinas2026systema}} &
\methodsrc{matching mean}{Systema~\citeyear{vinas2026systema}} &
\methodsrc{GEARS}{Roohani~\citeyear{roohani2024gears}} &
\methodsrc{CPA}{Lotfollahi~\citeyear{lotfollahi2023cpa}} &
\methodsrc{scGPT FT}{Cui~\citeyear{cui2024scgpt}} &
\gsrhead \\
\midrule
\dsrow{Norman2019}{\citep{norman2019manifolds}} & 20-DE & $-0.275\pm0.064$ & $0.237\pm0.099$ & $0.437\pm0.023$ & $-0.331\pm0.040$ & $0.434\pm0.027$ & $\mathbf{0.513\pm0.034}$ \\
 & All-gene & $-0.061\pm0.075$ & $\mathbf{0.312\pm0.098}$ & $0.288\pm0.044$ & $-0.014\pm0.012$ & $0.294\pm0.020$ & $0.287\pm0.035$ \\
\midrule
\dsrow{Adamson2016}{\citep{adamson2016}} & 20-DE & $0.087\pm0.095$ & $0.087\pm0.095$ & $0.014\pm0.198$ & $0.017\pm0.055$ & $0.243\pm0.506$ & $\mathbf{0.265\pm0.120}$ \\
 & All-gene & $0.003\pm0.052$ & $0.003\pm0.052$ & $0.125\pm0.090$ & $-0.030\pm0.006$ & $0.045\pm0.090$ & $\mathbf{0.288\pm0.046}$ \\
\midrule
\dsrow{Dixit2016}{\citep{dixit2016}} & 20-DE & $0.465\pm0.610$ & $0.465\pm0.610$ & $0.689\pm0.423$ & $0.316\pm0.209$ & $0.710\pm0.198$ & $\mathbf{0.960\pm0.025}$ \\
 & All-gene & $0.457\pm0.594$ & $0.457\pm0.594$ & $0.508\pm0.348$ & $0.014\pm0.009$ & $0.413\pm0.125$ & $\mathbf{0.826\pm0.093}$ \\
\midrule
\dsrow{Replogle K562}{\citep{replogle2022}} & 20-DE & $-0.230\pm0.013$ & $-0.230\pm0.013$ & $0.159\pm0.121$ & $0.190\pm0.011$ & $0.207\pm0.056$ & $\mathbf{0.219\pm0.060}$ \\
 & All-gene & $\mathbf{0.056\pm0.008}$ & $\mathbf{0.056\pm0.008}$ & $-0.012\pm0.018$ & $-0.030\pm0.008$ & $0.020\pm0.049$ & $0.020\pm0.028$ \\
\midrule
\dsrow{Replogle RPE1}{\citep{replogle2022}} & 20-DE & $-0.271\pm0.016$ & $-0.271\pm0.016$ & $0.253\pm0.071$ & $0.089\pm0.007$ & $0.025\pm0.040$ & $\mathbf{0.286\pm0.101}$ \\
 & All-gene & $0.077\pm0.008$ & $0.077\pm0.008$ & $0.128\pm0.090$ & $-0.019\pm0.004$ & $\mathbf{0.145\pm0.019}$ & $0.113\pm0.066$ \\
\midrule
\dsrow{Xu Kinetics}{\citep{xu2024perturbsci}} & 20-DE & $-0.044\pm0.015$ & $-0.044\pm0.015$ & $-0.018\pm0.011$ & $0.055\pm0.021$ & $0.044\pm0.039$ & $\mathbf{0.092\pm0.071}$ \\
 & All-gene & $\mathbf{0.149\pm0.018}$ & $\mathbf{0.149\pm0.018}$ & $0.011\pm0.004$ & $-0.025\pm0.004$ & $0.027\pm0.064$ & $0.051\pm0.030$ \\
\bottomrule
\end{tabular*}
\caption{Main results on six benchmarks under Systema perturbation-centered evaluation. 20-DE denotes Systema \texttt{corr\_20de\_allpert}, and All-gene denotes \texttt{corr\_all\_allpert}. Values are mean $\pm$ standard deviation over split seeds 1--3; bold marks the best mean in each row. Dataset citations are in the left column, and baseline references are shown in method headers.}
\label{tab:main_results}
\end{table*}

\begin{figure*}[!t]
    \centering
    \includegraphics[width=\textwidth]{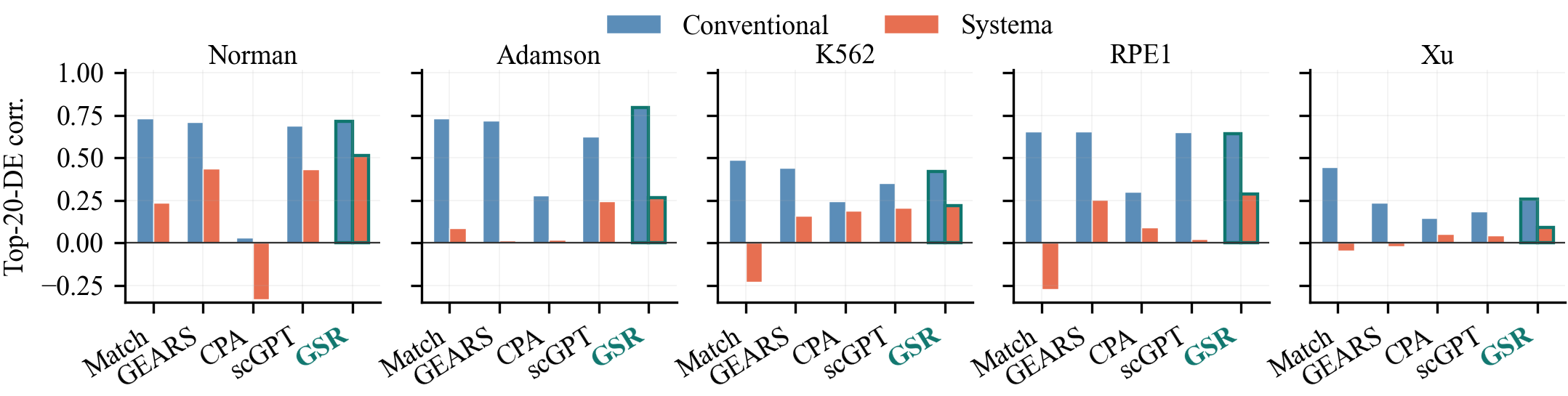}
    \caption{Systema exposes condition-specific residual prediction. Each panel fixes one dataset and compares conventional top-20-DE correlation with perturbation-centered Systema 20-DE correlation for representative baselines and final GSR.}
    \label{fig:systema_contrast}
\end{figure*}

\section{Experiments}
\label{sec:experiments}

\subsection{Experimental Setup}

\paragraph{Datasets and splits.}
We evaluate six perturbation screens: Norman2019 \cite{norman2019manifolds}, Adamson2016 \cite{adamson2016}, Dixit2016 \cite{dixit2016}, Replogle K562, Replogle RPE1 \cite{replogle2022}, and Xu Kinetics \cite{xu2024perturbsci}. All methods use the same canonical GEARS \texttt{simulation} splits stored in \texttt{adata.obs["split"]} for split seeds 1--3. Norman2019 serves as the mechanism benchmark because its held-out conditions contain mixed direct-support regimes ($n_{\mathrm{tr}}=0,1,2$). The other five screens contain all-unseen-single test conditions and therefore test extrapolation without direct single-gene support, where graph-derived and semantic evidence must be combined conditionally.

\paragraph{Baselines.}
We compare final GSR with two statistical controls, non-control mean and Systema matching-mean \cite{vinas2026systema}, and three learned predictors: GEARS \cite{roohani2024gears}, CPA \cite{lotfollahi2023cpa}, and fine-tuned scGPT \cite{cui2024scgpt}. Diagnostic views of GSR are not treated as separate final methods in the main comparison; the graph-grounded backbone view, semantic perturbation residual view, and gate variants appear only in mechanism analyses and ablations.

\paragraph{Metrics.}
Our primary measure is Systema 20-DE correlation: the perturbation-centered Pearson correlation over condition-specific top-20 DE genes \cite{vinas2026systema}. We also report perturbation-centered all-gene correlation, RMSE, and centroid accuracy as complementary views. Scores are averaged over conditions within each split seed and summarized as mean and standard deviation over seeds.

\begin{table*}[!t]
    \centering
    \begingroup
    \setlength{\tabcolsep}{2.5pt}
    \small
    \begin{tabular*}{0.98\textwidth}{@{\extracolsep{\fill}}llrrrrrr@{}}
    \toprule
    Support regime & Metric ($r \uparrow$) & nonctl mean & matching mean & GEARS & CPA & scGPT FT & \textbf{GSR (Ours)} \\
    \midrule
    \textbf{$n_{\mathrm{tr}}=0$} & 20-DE & $-0.234 \pm 0.094$ & $-0.234 \pm 0.094$ & $0.187 \pm 0.039$ & $-0.259 \pm 0.060$ & $0.144 \pm 0.076$ & $\mathbf{0.325 \pm 0.085}$ \\
    (both unseen) & All-gene & $0.030 \pm 0.131$ & $0.030 \pm 0.131$ & $0.169 \pm 0.044$ & $0.011 \pm 0.021$ & $0.093 \pm 0.039$ & $\mathbf{0.185 \pm 0.046}$ \\
    \midrule
    \textbf{$n_{\mathrm{tr}}=1$} & 20-DE & $-0.297 \pm 0.087$ & $0.529 \pm 0.142$ & $0.596 \pm 0.056$ & $-0.394 \pm 0.051$ & $0.609 \pm 0.045$ & $\mathbf{0.627 \pm 0.054}$ \\
    (one seen) & All-gene & $-0.117 \pm 0.067$ & $\mathbf{0.474 \pm 0.100}$ & $0.348 \pm 0.042$ & $-0.030 \pm 0.006$ & $0.400 \pm 0.021$ & $0.336 \pm 0.030$ \\
    \midrule
    \textbf{$n_{\mathrm{tr}}=2$} & 20-DE & $-0.388 \pm 0.183$ & $\mathbf{0.901 \pm 0.042}$ & $0.793 \pm 0.123$ & $-0.345 \pm 0.080$ & $0.863 \pm 0.036$ & $0.793 \pm 0.122$ \\
    (both seen) & All-gene & $-0.233 \pm 0.175$ & $\mathbf{0.758 \pm 0.034}$ & $0.520 \pm 0.100$ & $-0.047 \pm 0.013$ & $0.650 \pm 0.015$ & $0.468 \pm 0.131$ \\
    \midrule
    \multirow{2}{*}{\textbf{All}} & 20-DE & $-0.275 \pm 0.064$ & $0.237 \pm 0.099$ & $0.437 \pm 0.023$ & $-0.331 \pm 0.040$ & $0.434 \pm 0.027$ & $\mathbf{0.513 \pm 0.034}$ \\
    & All-gene & $-0.061 \pm 0.075$ & $\mathbf{0.312 \pm 0.098}$ & $0.288 \pm 0.044$ & $-0.014 \pm 0.012$ & $0.294 \pm 0.020$ & $0.287 \pm 0.035$ \\
    \bottomrule
    \end{tabular*}
    \caption{Norman2019 support-regime reliability under Systema perturbation-centered evaluation. $n_{\mathrm{tr}}$ counts how many target genes in a held-out combination appeared as training single-gene perturbations; row counts for $n_{\mathrm{tr}}=0/1/2$ are 147/147/39 across split seeds 1--3.}
    \label{tab:support_competence}
    \endgroup
\end{table*}

\begin{figure*}[!t]
    \centering
    \includegraphics[width=0.98\textwidth]{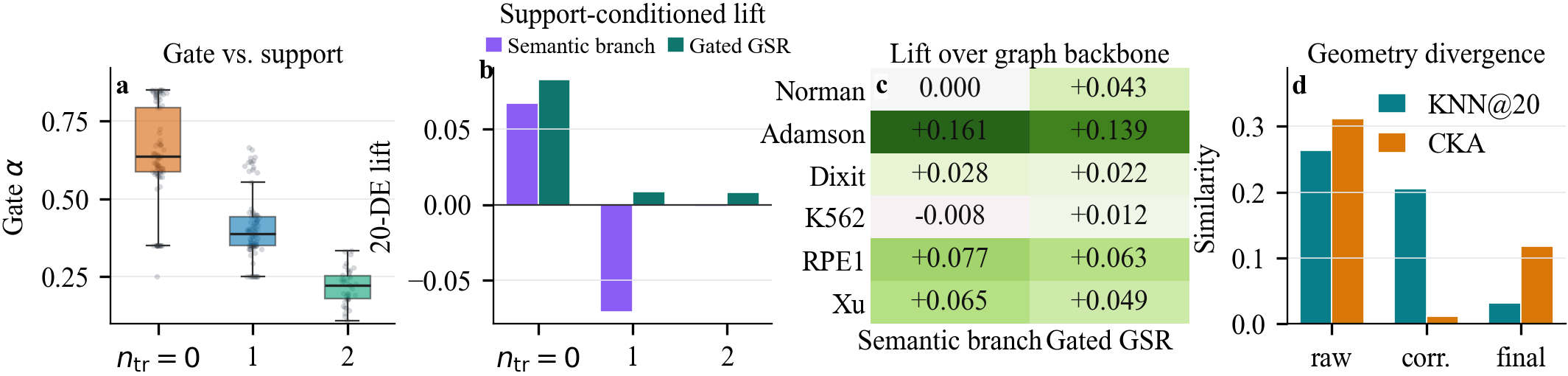}
    \caption{Routing under reliability mismatch: (a--c) gate vs.\ support and lifts; (d) backbone--semantic perturbation-track similarity (KNN@20, CKA) at pre-injection (\emph{raw}), post-injection (\emph{corr.}), and post-GNN (\emph{final}).}
    \label{fig:routing_mechanism_evidence}
\end{figure*}

\paragraph{Implementation and leakage control.}
GSR model seeds and checkpoints are selected only with validation top-20-DE MSE. Test centroids are never used for checkpointing, graph construction, semantic-prior construction, or gate selection. Gate features and routing manifests contain only inference-available support, graph, semantic, and disagreement evidence; they exclude test labels, oracle route preferences, and condition-level test scores. Standard GEARS preprocessing, hyperparameters, and Systema evaluation protocols are used throughout.

\subsection{Evaluation Rationale: Perturbation-Centered Metrics}

Before comparing methods, we ask whether the metric rewards condition-specific residual recovery or generic perturbed-state matching. Figure~\ref{fig:systema_contrast} contrasts conventional top-20-DE correlation with Systema perturbation-centered 20-DE correlation on five diagnostic benchmarks. Statistical prototype methods such as non-control mean and matching-mean can look strong under conventional scoring because they reproduce the shared perturbed-state direction; their scores drop once Systema removes that shared direction and evaluates condition-specific residuals. This motivates using perturbation-centered metrics for the remaining experiments.

\subsection{Main Results on Six Benchmarks}
\label{sec:results}

Having established that conventional scoring can reward shared perturbed-state matching, we next test whether complete GSR improves condition-specific prediction across datasets. Under identical splits, GSR attains the highest three-seed mean \texttt{corr\_20de\_allpert} on every benchmark, with absolute gains reaching approximately +0.25 over the strongest non-GSR baseline (Table~\ref{tab:main_results}). Although the margins vary across screens, this ordering spans both Norman2019's mixed-support combinations and the all-unseen-single screens. Because Systema removes the shared perturbed-state reference, the comparison targets condition-specific residual recovery rather than generic prototype matching. All-gene rankings are more mixed, consistent with GSR's focus on perturbation-specific DE residuals rather than broad average correlation.

\subsection{Support-Regime Analysis on Norman2019}

To test whether reliability depends on support, we stratify Norman2019 by direct training support. Table~\ref{tab:support_competence} groups held-out conditions by $n_{\mathrm{tr}}$, the number of target genes previously seen as training single-gene perturbations. In the unsupported and partially supported regimes, final GSR has the best primary score among compared methods. In the fully supported regime, matching-mean and scGPT are strong, and GSR remains competitive rather than forcing semantic correction.

At $n_{\mathrm{tr}}=0$, GSR's advantage is consistent with limited direct graph support attenuating condition-specific residual recovery; GSR can admit semantic correction when its label-free evidence favors doing so. Figure~\ref{fig:routing_mechanism_evidence} (a,b) provides the corresponding mechanism view: the gate assigns larger semantic-residual weights when graph support is weak and contracts toward the graph-side estimate as direct support appears. Condition-level $\alpha_c$ values and evidence features are logged per seed for auditability.

\begin{figure*}[!t]
    \centering
    \includegraphics[width=0.995\textwidth]{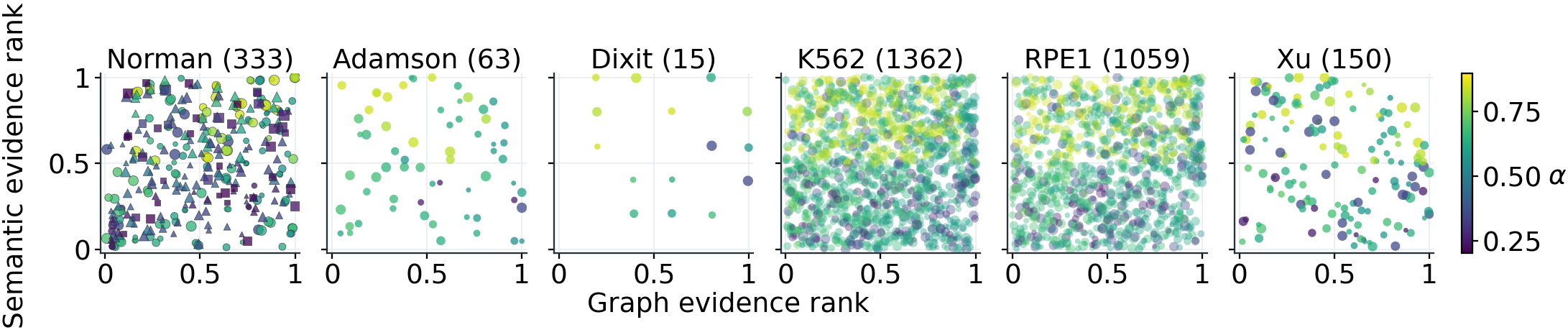}
    \caption{Condition-wise evidence-to-alpha map across six benchmarks. Each point is a held-out perturbation condition. Axes are rank-normalized label-free graph and semantic evidence, and color denotes the Evidence Gate residual-admission coefficient $\alpha$. In Norman2019, circle, triangle, and square markers denote $n_{\mathrm{tr}}=0/1/2$.}
    \label{fig:evidence_atlas}
\end{figure*}

\subsection{Routing Behavior of the Evidence Gate}

To audit the gate, Figure~\ref{fig:evidence_atlas} maps every held-out condition from rank-normalized graph and semantic evidence to $\alpha_c$. Point size uses only label-free disagreement; neither labels nor performance-derived quantities affect visualization or routing. Because every feature and output is logged, decisions are auditable rather than hidden in implicit cross-attention. Dataset-specific distributions and Norman2019 support markers show bounded condition-level admission, not fixed switching or post-hoc interpolation.

\begin{figure}[t]
    \centering
    \includegraphics[width=0.86\linewidth]{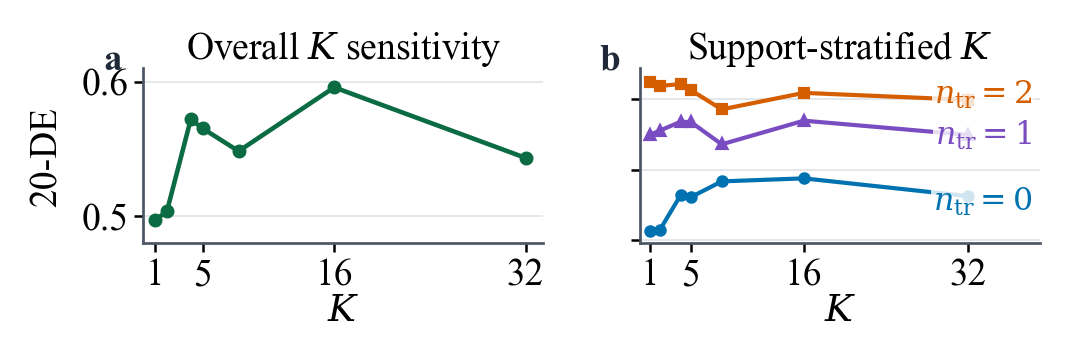}

    \includegraphics[width=0.86\linewidth]{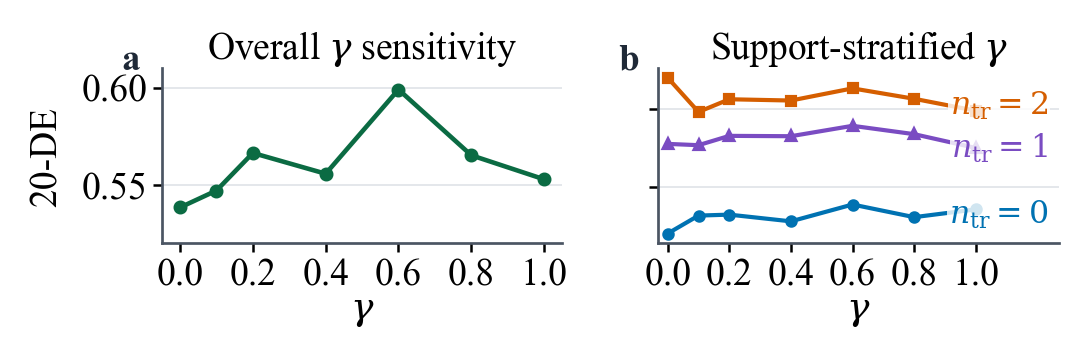}
    \caption{Norman2019 propagation sensitivity. Multi-hop size $K$ and decay $\gamma$ show useful yet non-monotonic propagation across support regimes.}
    \label{fig:propagation_sensitivity}
\end{figure}

\begin{table}[t]
    \centering
    \setlength{\tabcolsep}{1.4pt}
    \small
    \begin{tabular*}{\linewidth}{@{\extracolsep{\fill}}lrrrr@{}}
    \toprule
    Variant & Prim. $\uparrow$ & All $\uparrow$ & RMSE $\downarrow$ & Cent. $\uparrow$ \\
    \midrule
    Full GSR & $\mathbf{0.513}$ & $0.287$ & $0.078$ & $0.611$ \\
    Always admit sem. & $0.470$ & $0.293$ & $0.079$ & $\mathbf{0.620}$ \\
    Hard gate & $0.501$ & $0.279$ & $0.083$ & $\mathbf{0.620}$ \\
    No GenePT & $0.479$ & $0.273$ & $0.075$ & $0.551$ \\
    Random prior & $0.485$ & $0.263$ & $0.080$ & $0.602$ \\
    No TopoPE/rewire & $0.460$ & $0.271$ & $\mathbf{0.070}$ & $0.542$ \\
    Ctrl graph & $0.460$ & $\mathbf{0.322}$ & $\mathbf{0.070}$ & $0.549$ \\
    \bottomrule
    \end{tabular*}
    \caption{Core Norman2019 ablations. Prim./All: Systema top-20-DE and all-gene residual correlations; RMSE: all-gene error; Cent.: centroid accuracy. No TopoPE/rewire removes both topology channels.}
    \label{tab:ablations}
\end{table}

\subsection{Ablation Study and Sensitivity Analysis}

Table~\ref{tab:ablations} tests GSR's routing, semantic correction, and graph construction. Fixing semantic admission to one lowers the primary score from 0.513 to 0.470, isolating the value of bounded admission. Removing GenePT or using a random prior also lowers this score, so the gain does not follow from extra capacity alone. Topology and control-graph ablations expose a context-dependent primary/all-gene trade-off. These controls support conditional use of both evidence sources; the geometry analysis diagnoses representation change without claiming every early-fusion design fails.

Figure~\ref{fig:propagation_sensitivity} confirms non-monotonic dependence on $K$ and $\gamma$: intermediate propagation works best, while support strata respond differently, reinforcing condition-specific reliability.

\section{Conclusion}

Single-cell perturbation prediction requires extrapolation under limited experimental coverage and strong cell-context dependence. The central challenge is therefore not simply to combine structural and semantic priors, but to determine when semantic information should correct a graph-side prediction. GSR addresses this challenge through label-free, condition-level control of a bounded semantic residual while retaining the graph-side response as an explicit anchor.

Across six benchmark datasets evaluated with Systema \cite{vinas2026systema}, GSR achieves the highest mean 20-DE correlation among the compared methods. Support-stratified analyses, the evidence-to-alpha map, and targeted ablations show that graph-side and semantic evidence are useful in different conditions: semantic correction can aid extrapolation under weak graph support, but unconditional admission can introduce context-irrelevant information. These findings support reliability-controlled residual admission as an interpretable alternative to unconditional graph--semantic fusion. Future work can extend this principle to context-aware routing and targets beyond transcriptomic centroids.

\section*{Acknowledgments}
This work was supported in part by the National Natural Science Foundation of China (Grant Nos. 62572064, 62550138, 62672060, and 62472329).

\bibliography{gsr_aaai27}

\end{document}